%% file: main.tex
\documentclass[conference]{IEEEtran}
\IEEEoverridecommandlockouts
\usepackage{cite}
\usepackage{amsmath,amssymb,amsfonts}
\usepackage{algorithmic}
\usepackage{graphicx}
\usepackage{textcomp}
\usepackage{xcolor}
\usepackage[a4paper, total={184mm,239mm}]{geometry}
\def\BibTeX{{\rm B\kern-.05em{\sc i\kern-.025em b}\kern-.08em
    T\kern-.1667em\lower.7ex\hbox{E}\kern-.125emX}}

\input{settings}

\begin{document}

\title{\texttt{VeriTune}: Synthesis-Driven Preference Alignment for LLM-Based RTL Code Generation}

\author{\IEEEauthorblockN{Saeid Rajabi, Chengmo Yang, and Satwik Patnaik}
\IEEEauthorblockA{\textit{Department of Electrical \& Computer Engineering} \\
\textit{University of Delaware}, Newark, DE, USA \\
\{srajabi, chengmo, satwik\}@udel.edu}
}

\maketitle

\begin{abstract}
\input{abstract}
\end{abstract}

% \keywords{Large language models, RTL code generation, Preference alignment.}

\input{texfiles/Sec1_Intro}
\input{texfiles/Sec2_Background}

\input{texfiles/Sec3_Method}

\input{texfiles/Sec4_Exp}

\input{texfiles/Sec5_Results}

% \input{texfiles/Sec6_Discussion}
\input{texfiles/Sec7_Conclusion}

\clearpage
\newpage
\bibliographystyle{IEEEtran}
\bibliography{main}

\end{document}

%% file: settings.tex
\usepackage{setspace}
\def\smallerspacecaption{\vspace{-2mm}}

\usepackage{multirow}

\usepackage[implicit=true,hidelinks]{hyperref}
\usepackage{xcolor}
\definecolor{darkgreen}{RGB}{0,100,0}
\usepackage{listings}
\usepackage{listings}

\usepackage{pifont}
\usepackage{xcolor}

\usepackage{xcolor}

\usepackage{tikz}
\newcommand*\circled[1]{\tikz[baseline=(char.base)]{
            \node[shape=circle,draw,inner sep=1pt] (char) {#1};}}

\usepackage{array,booktabs,colortbl,xcolor}
\definecolor{good}{HTML}{C6E6C1}   % green
\definecolor{warn}{HTML}{FCE9B2}   % yellow
\definecolor{bad}{HTML}{F6C6C6}    % red
\newcommand{\greencell}{\cellcolor{good}}
\newcommand{\yellowcell}{\cellcolor{warn}}
\newcommand{\redcell}{\cellcolor{bad}}

\usepackage{array,booktabs,xcolor,listings}

\lstdefinestyle{rtltiny}{
  basicstyle=\scriptsize\ttfamily,
  columns=fullflexible,
  keepspaces=true,
  showstringspaces=false,
  frame=none,
  aboveskip=0pt,
  belowskip=0pt,
  xleftmargin=0pt,
  xrightmargin=0pt
}

\usepackage[most]{tcolorbox}
\usepackage{listings,xcolor,booktabs,array,makecell}
\usepackage{caption}

\tcbset{
  mygreenbox/.style={
    colback=green!10,
    colframe=green!60!black,
    boxrule=0.4pt,
    sharp corners,
    left=1.5pt,
    right=1.5pt,
    top=0pt,        % very tight top padding
    bottom=0pt      % very tight bottom padding
  },
  myredbox/.style={
    colback=red!10,
    colframe=red!60!black,
    boxrule=0.4pt,
    sharp corners,
    left=1.5pt,
    right=1.5pt,
    top=0pt,
    bottom=0pt
  }
}

\lstdefinestyle{veritiny}{
  language=Verilog,
  basicstyle=\ttfamily\scriptsize, % KEEP same font size
  columns=fullflexible,
  keepspaces=true,
  showstringspaces=false,
  aboveskip=0pt,
  belowskip=0pt
}

\usepackage{xcolor}
\usepackage{mdframed}
\newmdenv[
    frametitlefont=\small\bfseries, % Smaller title font
    frametitlebackgroundcolor=gray!20,
    backgroundcolor=gray!5,
    linecolor=black,
    linewidth=0.8pt, % Slightly thinner line
    roundcorner=3pt, % Smaller round corners
    innertopmargin=0.7\baselineskip, % Reduced space below title
    innerbottommargin=0.7\baselineskip, % Reduced space inside bottom
    innerleftmargin=6pt, % Reduced side margins
    innerrightmargin=6pt,
    skipabove=0.5\baselineskip, % Reduced space above box
    skipbelow=0.5\baselineskip % Reduced space below box
]{compactpromptbox} % Renamed to 'compactpromptbox'

\usepackage{booktabs,array,xcolor,listings}
\lstdefinestyle{veritiny}{
  language=Verilog,
  basicstyle=\ttfamily\tiny,
  columns=fullflexible,
  breaklines=true,
  keepspaces=true,
  escapeinside={(*@}{@*)} % enables (\*@ ... @*\) LaTeX in listings
}
\usepackage{mdframed}
\lstdefinestyle{svatiny}{
  basicstyle=\ttfamily\scriptsize,
  columns=fullflexible,
  keepspaces=true,
  showstringspaces=false,
  frame=single,
  numbers=left,
  numberstyle=\tiny,
  xleftmargin=1.2em,
  breaklines=true,
  aboveskip=4pt,
  belowskip=4pt,
  escapeinside={(*@}{@*)} % <-- use (*@ ... @*) around LaTeX escapes
}

\usepackage{multirow}

\usepackage{amsmath}
\usepackage{bm}
\usepackage{graphicx}
\graphicspath{{incl/}}

\usepackage{booktabs,tabularx,array,multirow}

\usepackage[dvipsnames]{xcolor}
\usepackage{pifont}

\usepackage{siunitx}
\usepackage{listings}
\lstdefinestyle{rtltiny}{
  basicstyle=\scriptsize\ttfamily, columns=fullflexible, keepspaces=true,
  showstringspaces=false, frame=none, aboveskip=0pt, belowskip=0pt,
  xleftmargin=0pt, xrightmargin=0pt
}
\lstdefinestyle{veritiny}{
  language=Verilog, basicstyle=\ttfamily\tiny, columns=fullflexible,
  breaklines=true, keepspaces=true, escapeinside={(*@}{@*)}
}
\lstdefinestyle{svatiny}{
  basicstyle=\ttfamily\scriptsize, columns=fullflexible, keepspaces=true,
  showstringspaces=false, frame=single, numbers=left, numberstyle=\tiny,
  xleftmargin=1.2em, breaklines=true, aboveskip=4pt, belowskip=4pt,
  escapeinside={(*@}{@*)}
}
\lstdefinestyle{svamini}{
  style=svatiny, basicstyle=\ttfamily\scriptsize, aboveskip=2pt, belowskip=2pt,
  framesep=2pt, xleftmargin=0pt, xrightmargin=0pt, breaklines=true, linewidth=\columnwidth
}
\usepackage{subcaption}

\usepackage[ruled,vlined]{algorithm2e}

\usepackage{cleveref}

\usepackage{tikz}

\definecolor{good}{HTML}{C6E6C1}
\definecolor{warn}{HTML}{FCE9B2}
\definecolor{bad}{HTML}{F6C6C6}
\definecolor{SRPurple}{HTML}{6F42C1}

\usepackage{caption}
\lstdefinestyle{svamini}{
  style=svatiny,
  basicstyle=\ttfamily\scriptsize,   % shrink font
  aboveskip=2pt, belowskip=2pt,      % less vertical gap
  columns=fullflexible,
  keepspaces=true,
  framesep=2pt,
  xleftmargin=0pt,
  xrightmargin=0pt,
  breaklines=true, 
  breakatwhitespace=false, 
  linewidth=\columnwidth
}

\usepackage{listings}
\usepackage[most]{tcolorbox} % for prompt/green/red boxes
\tcbuselibrary{listings,skins,breakable}

\usepackage{xcolor}

\usepackage{makecell}

\usepackage{enumitem}
\usepackage[dvipsnames]{xcolor}
\definecolor{SRPurple}{HTML}{6F42C1} % tweak shade if you like

\usepackage{enumitem}
\setlist{nosep,leftmargin=*}

\usepackage{pgfmath}
\usepackage{siunitx}

%% file: abstract.tex
Large language models (LLMs) have shown strong potential for generating Register-Transfer Level (RTL) code from natural language specifications. 
However, many LLM-generated designs are not synthesizable, making them unusable in chip design flows. 
Existing methods optimize LLMs for functional correctness or improve design quality, but do not directly fine-tune LLMs to produce synthesizable RTL, despite its importance.
To bridge this gap, this work introduces \texttt{VeriTune}, the first synthesis-driven LLM alignment framework for RTL code generation.
\texttt{VeriTune} uses the synthesis engine as a deterministic, verifiable oracle to provide binary pass-or-fail feedback for preference alignment toward synthesizability, teaching a model the structural patterns to avoid by learning from its own synthesis failures. 
It further incorporates cross-model knowledge transfer to broaden this supervision beyond a single model's experience using other open-source models.
We demonstrate the generalizability of \texttt{VeriTune} by applying it to three open-source LLMs: Qwen-2.5-7B, Qwen-2.5-Coder-7B, and Llama-3.1-8B.
Experimental results show that \texttt{VeriTune} achieves up to 96.0\% synthesis pass rate on a large-scale benchmark and 98.7\% on VerilogEval, substantially outperforming existing methods.

%% file: texfiles/Sec1_Intro.tex
\section{Introduction}
\label{sec:introduction}
Growing chip design complexity has made manual creation of Register-Transfer Level (RTL)
descriptions a major bottleneck in the chip design cycle~\cite{zehua2024betterv}. 
Meanwhile, large language models (LLMs) have shown
strong code generation capabilities~\cite{chen2021codex,li2023starcoder},
motivating their use for RTL code 
generation. 
As commercial APIs pose IP leakage and security risks~\cite{mashnoor2025circuitguard}, open-source models are preferable.
Open-source LLMs have been applied across 
% different stages of 
the IC design
flow~\cite{liu2024rtlcoder,thakur2024verigen,rajabi2025stellar,bai2025assertionforge,wu2024chateda,lu2025autoeda},
with RTL generation from natural language attracting particular interest, as RTL
is the source of the design flow and shapes all downstream effort.

\begin{figure}[t]
    \centering
    \includegraphics[width=\linewidth]{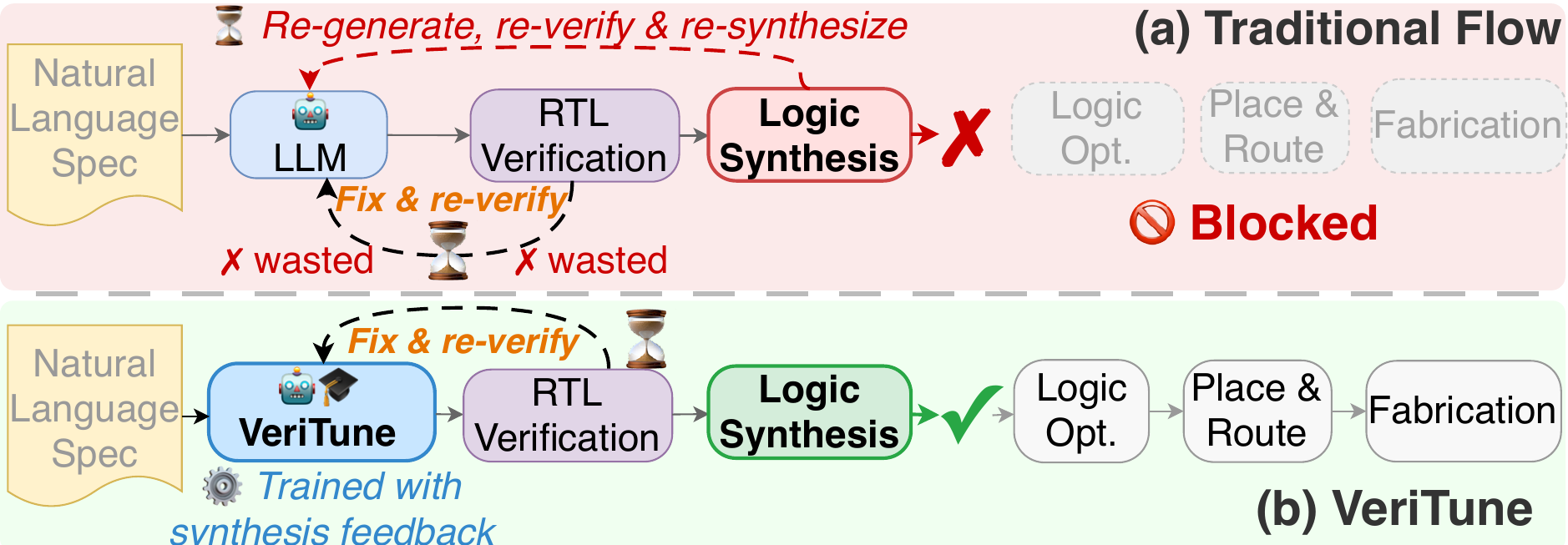}
    \caption{(a) Synthesis failure blocks all downstream stages, wasting code generation and
verification effort. (b) \texttt{VeriTune}, trained with synthesis feedback, passes synthesis directly.}
    \label{fig:IC_design_flow}
\end{figure}

Unlike general-purpose code generation where evaluation emphasizes syntactic and functional correctness~\cite{chen2021codex,chen2022codet,austin2021program}, RTL must pass
through EDA (Electronic Design Automation) tools to be useful.
RTL is typically verified for functional correctness against design intent before proceeding through downstream stages.
As shown in Fig.~\ref{fig:IC_design_flow}(a), a key subsequent step is logic synthesis, which maps RTL to a gate-level representation. 
If the design cannot be synthesized due to structural issues or non-synthesizable constructs, 
all subsequent stages are blocked, wasting the RTL generation effort and prior verification effort. 
\textbf{In practice, LLM-generated RTL code frequently violates synthesis constraints.}

Existing efforts on improving LLM-generated RTL have two \textbf{key limitations}. 
First, \textit{synthesizability is not an explicit training objective}. 
Methods either ignore synthesis outcomes in training data~\cite{liu2024rtlcoder,nadimi2025pyranet}, expose models to flawed code~\cite{zhao2025codev,calzada2025verilogdb}, or train only on synthesizable RTLs~\cite{yubeatonverithoughts,akyash2025rtl++}, discarding lessons that can be taken from non-synthesizable patterns.
Likewise, recent reinforcement learning (RL) approaches~\cite{wang2025verireason,teng2025verirl,zhao2025rtlppa}
target functional correctness or design quality, overlooking synthesizability similarly.
Second, \textit{models rarely learn from their own mistakes}. 
Previous efforts either
depend on static datasets without considering the target model's own knowledge~\cite{zhou2024wpo}, or do not perform targeted learning from the model's own failures.

To overcome these limitations, one needs an approach that treats synthesizability as an explicit training objective, targets each model's blind spots, and expands supervision beyond a single model.
Towards this goal we propose \texttt{VeriTune}, the first-of-its-kind
framework that treats RTL code generation as a verifiable preference-learning problem
guided by synthesis feedback from EDA tools. 
\texttt{VeriTune} leverages the deterministic, binary nature of synthesis outcomes to
provide automated pass-or-fail supervision for preference alignment. 
Inspired by how humans improve by identifying and correcting recurring errors,
\texttt{VeriTune} goes beyond static training data. 
Specifically, after an initial alignment on existing synthesis-labeled data, it
probes the model's own generation behavior to identify the 
synthesis failure patterns
it is prone to produce, and trains it to avoid them. \texttt{VeriTune} further uses multiple open-source models to mine
diverse failure patterns, broadening learning supervision beyond any single model's experience.
Overall, the main contributions of this work include:

\begin{itemize}
\item \textbf{\texttt{VeriTune}}, the first approach to formulate RTL code
generation as a verifiable preference learning problem, using EDA synthesis feedback
to reinforce synthesizable patterns and suppress non-synthesizable ones.

\item \textbf{On-Policy Hard Negative Mining}, which probes the model's own
generations for synthesis failures and incorporates them into training, correcting the specific
structural errors that the model is prone to produce.

\item \textbf{Cross-Model Knowledge Transfer}, which incorporates synthesis
experience from multiple open-source LLMs with distinct generation profiles into
training, helping models learn from each other and expanding supervision beyond the
knowledge capacity of any single model.

\item \textbf{Comprehensive Evaluation} across three open-source LLMs (Qwen-2.5-7B,
QwenCoder-2.5-7B, and Llama-3.1-8B) and multiple benchmarks, reaching up to 98.7\%
Synth@1 on standard benchmarks (+18.5 points over pretrained), while reducing
synthesis errors by up to 15$\times$ and improving functional correctness by
1.7$\times$.
\end{itemize}

The rest of the paper is organized as follows. Section~\ref{sec:related_work} briefly reviews related work, and Section~\ref{sec:VeriTune} details \texttt{VeriTune} design. Section~\ref{sec:exp_setup} explains experimental setup, 
and Section~\ref{sec:results} presents experimental results and ablation studies. 
Finally, Section~\ref{sec:Conclusion} concludes the paper.

%% file: texfiles/Sec2_Background.tex
\section{Related Work}
\label{sec:related_work}

\subsection{LLM-based RTL Generation}

LLMs have been applied to RTL generation through supervised fine-tuning (SFT), with methods differing in how they curate training data and handle synthesis outcomes (Table~\ref{tab:related}).

Early efforts focus on data curation. VeriGen~\cite{thakur2024verigen} fine-tunes on
scraped Verilog, and RTLCoder~\cite{liu2024rtlcoder} and
OriGen~\cite{cui2024origen} address data scarcity through LLM-generated instruction and code-to-code augmentation. CraftRTL~\cite{liu2025craftrtl} enriches training signal by adding K-maps and state
% -transition 
diagrams.
PyraNet~\cite{nadimi2025pyranet} applies curriculum learning over labeled problems, and
BetterV~\cite{zehua2024betterv} steers generation toward EDA objectives via
Verilog-to-C translation. However, \textbf{none of these methods incorporates
synthesis outcomes into data curation or training.}

Several works recognize synthesizability in data preparation.
RTL++~\cite{akyash2025rtl++} filters out non-synthesizable code during data curation prior to fine-tuning. VeriThoughts~\cite{yubeatonverithoughts} trains 
% exclusively 
on the MetRex dataset~\cite{abdelatty2025metrex} composed of synthesizable RTL designs only. VerilogDB~\cite{calzada2025verilogdb} runs
synthesis during pre-processing to retain only valid samples. \textbf{All
these approaches treat synthesizability as a data filtering criterion rather than an
explicit training signal.} While training on synthesizable-only data makes valid code more
probable, the model is never exposed to non-synthesizable patterns and cannot
learn to recognize the structural errors that cause synthesis failures.

Recently, reinforcement learning (RL) has been used to incorporate
execution-based feedback into fine-tuning.
VeriReason~\cite{wang2025verireason} uses a multi-level reward combining testbench execution and structural correctness to enhance functional accuracy.
VeriRL~\cite{teng2025verirl} trains a learned reward model to feedback during RL fine-tuning, and
RTL-PPA~\cite{zhao2025rtlppa} learns using offline pairs from post-synthesis PPA metrics. These approaches face three limitations:
\textit{(i) Non-deterministic feedback.} 
Execution-based rewards depend on testbench
quality and coverage~\cite{wang2025verireason}, introducing noise and motivating a
deterministic, verifiable signal for training.
\textit{(ii) Generalization of reward model.} Reward models approximating code
correctness~\cite{teng2025verirl}, which add generalization risk and are redundant where an
oracle exists for a task.
\textit{(iii) Synthesizability as a prerequisite.} Functional
correctness~\cite{teng2025verirl,wang2025verireason} and PPA~\cite{zhao2025rtlppa}
are both valid objectives, but neither is meaningful unless the design can be
realized in hardware. A design that fails synthesis yields no PPA metrics and cannot
progress toward fabrication (Fig.~\ref{fig:IC_design_flow}(a)). Synthesizability is
thus taken for granted rather than optimized for.

\subsection{From SFT to Preference Alignment}

\textbf{Supervised Fine-Tuning (SFT)} minimizes cross-entropy loss against reference implementations. While effective for domain adaptation, it treats all samples equally and cannot incorporate external-verifier feedback into training.
\textbf{Reinforcement Learning from Human Feedback
(RLHF)}~\cite{ouyang2022rlhf,christiano2017deep,ziegler2019fine} adds such feedback
by training a reward model on human preference annotations, then optimizing the
policy over its own generations (\textit{e.g.}, PPO~\cite{schulman2017ppo}). It is
costly to annotate data at scale, and the learned reward model is prone to
mis-generalization and reward hacking~\cite{casper2023open}.
\textbf{Direct Preference Optimization (DPO)}~\cite{rafailov2023dpo} removes need to reward model by optimizing directly from preference pairs.
Applying these techniques to the synthesis objective faces two barriers. First, unlike
testbench execution which offers partial credit, synthesis outcomes are binary,
making RL reward shaping infeasible and causing severe convergence difficulties under sparse binary rewards~\cite{andrychowicz2017hindsightSparseReward}. Second, DPO is equally
unsuitable, as hardware datasets provide one reference implementation per
specification and thus no natural source of paired comparisons.
\textbf{Kahneman-Tversky Optimization (KTO)}~\cite{ethayarajh2024kto} removes this
requirement by operating on \textit{unpaired} binary feedback, each sample labeled desirable or undesirable. Grounded in prospect
theory~\cite{kahneman2013prospect}, its objective weights undesirable outcomes more
heavily than desirable ones making it well suited to binary verifier signals.

\begin{table}[t]
\centering
\caption{Use of synthesis in prior RTL generation methods.}
\smallerspacecaption
% \smallerspacecaption
\label{tab:related}
\setlength{\tabcolsep}{4pt}
\renewcommand{\arraystretch}{1.0}
\resizebox{\columnwidth}{!}{
\begin{tabular}{lcccc}
\toprule
& & \textbf{Optimization} & \textbf{Training} & \textbf{Synthesizability} \\
\textbf{Model} & \textbf{Approach} & \textbf{Target}& \textbf{Feedback} & \textbf{Optimized}\\
\midrule
VeriGen~\cite{thakur2024verigen}, RTLCoder~\cite{liu2024rtlcoder}        & SFT & Functional & --                          & \redcell No \\
% RTLCoder~\cite{liu2024rtlcoder}         & SFT & Functional & --                          & \redcell No \\
OriGen~\cite{cui2024origen}, CraftRTL~\cite{liu2025craftrtl}              & SFT & Functional & --                          & \redcell No \\
BetterV~\cite{zehua2024betterv}           & SFT & PPA        & --                          & \redcell No \\
% CraftRTL~\cite{liu2025craftrtl}         & SFT & Functional & --                          & \redcell No \\
PyraNet~\cite{nadimi2025pyranet}        & SFT & Functional & --                          & \redcell No \\
RTL++~\cite{akyash2025rtl++}            & SFT & Functional & --                          & \yellowcell Filter only \\
VeriThoughts~\cite{yubeatonverithoughts}& SFT & Functional & --                          & \yellowcell Filter only \\
VerilogDB~\cite{calzada2025verilogdb}, MetRex~\cite{abdelatty2025metrex}              & Dataset & --     & --                          & \yellowcell Filter only \\
% MetRex~\cite{abdelatty2025metrex}              & Dataset & --     & --                          & \yellowcell Filter only \\
\midrule
VeriReason~\cite{wang2025verireason}    & RL  & Functional & Testbench (direct)          & \redcell No \\
VeriRL~\cite{teng2025verirl}            & RL  & Functional & Testbench (reward model)    & \redcell No \\
RTL-PPA~\cite{zhao2025rtlppa}           & DPO & PPA        & Post-synthesis metrics & \redcell No \\
\midrule
\textbf{\texttt{VeriTune} (Ours)} & \textbf{KTO} & \textbf{Synthesizability} & \textbf{Synthesis oracle} & \greencell \textbf{Yes} \\
\bottomrule
\end{tabular}
}
\end{table}

%% file: texfiles/Sec3_Method.tex
% \vspace{-20pt}
\section{\texttt{VeriTune} Framework}
\label{sec:VeriTune}

\subsection{Problem Formulation}
\label{sec:problem_formulation}

Given a natural language specification $x$, RTL generation produces a synthesizable implementation $y$ in a 
language such as Verilog.
RTL designs may fail synthesis 
for reasons beyond syntax errors, including structural issues like undriven 
signals and combinational loops, as well as simulation-only constructs such as 
delays and \textit{initial} blocks. 
A synthesis tool other than a syntax linter can detect these, by compiling RTL to a gate-level netlist and returning a deterministic verdict.
\textbf{The synthesis tool is therefore a ground-truth oracle for synthesizability,
free from learned predictions or human judgment.}

Let $\texttt{Synth}: y \rightarrow \{0,1\}$ return 1 if a design passes synthesis without errors and
0 otherwise. Given $\mathcal{D} = \{(x_i, y_i)\}_{i=1}^{N}$, samples are labeled
desirable or undesirable by synthesis outcome:
\begin{align}
    \mathcal{D}^{+} &= \{(x, y) \in \mathcal{D} : \texttt{Synth}(y) = 1\} \\
    \mathcal{D}^{-} &= \{(x, y) \in \mathcal{D} : \texttt{Synth}(y) = 0\}
\end{align}

The objective is a policy $\pi_\theta$ that maximizes the likelihood of synthesizable designs and minimizes that of non-synthesizable ones. These labels are naturally unpaired, making them directly compatible with unpaired preference optimization techniques.

\subsection{KTO as the Training Objective}
\label{sec:kto_objective}

Given unpaired binary labels from the oracle, the Kahneman-Tversky 
Optimization (KTO)~\cite{ethayarajh2024kto} is adopted as the training objective. 
Let $\pi_\theta$ denote the trained policy and
$\pi_{\text{ref}}$ a frozen reference initialized from the same checkpoint. The implicit preference score (reward) is the log-likelihood ratio:
\begin{equation}
    r_{\theta}(x, y) = \log \frac{\pi_\theta(y \mid x)}{\pi_{\text{ref}}(y \mid x)}
\end{equation}
where $\pi_\theta(y \mid x)$ is the likelihood assigned by the model to sequence 
$y$ conditioned on specification $x$. 
In simplified form, KTO transforms this score through a prospect-theoretic utility
incorporating the synthesis label:
% \vspace{-5pt}
\begin{equation}
    v(x, y) \propto 
    \begin{cases} 
      \lambda_D \cdot \sigma(r_\theta(x, y)) & \text{if } y \text{ synthesizable} \\
      \lambda_U \cdot \sigma(-r_\theta(x, y)) & \text{if } y \text{ non-synthesizable}
    \end{cases}
\end{equation}
where $\sigma$ is the logistic function and $\lambda_D$, $\lambda_U$ weight desirable
and undesirable outcomes. KTO optimizes expected utility over the dataset, raising
the likelihood of synthesizable samples and lowering that of non-synthesizable ones.
Setting $\lambda_U > \lambda_D$ introduces \textit{loss aversion}, penalizing
failures more heavily than successes. This aligns the model toward synthesizability
without paired preferences or a learned reward model.

\subsection{Stage 1: Offline Synthesis-Guided Alignment}
\label{sec:stage1}

Following Section~\ref{sec:problem_formulation}, we construct an offline preference
dataset by synthesizing an existing RTL dataset, labeling each sample as desirable
($\mathcal{D}^{+}$) or undesirable ($\mathcal{D}^{-}$).

As synthesis error types are highly imbalanced, a random split would under-represent
rare ones. Instead, we partition the labeled dataset into a training split
($\mathcal{D}_{\text{train}}$), a reserved mining split ($\mathcal{D}_{\text{mine}}$,
Section~\ref{sec:stage2}), and a test split ($\mathcal{D}_{\text{test}}$, held out
from all training), stratified by error category, code size, and design type
(sequential vs.\ combinational). This lets rare error types and complex designs
appear proportionally in training rather than only the most frequent patterns.

After stratification, we perform an initial warm-up alignment (Fig.~\ref{fig:VeriTune_framework}, Stage~1), training base model $\pi_0$ on $\mathcal{D}_{\text{train}}$ with the KTO objective. This produces
an intermediate model $\pi_1$ with basic Verilog fluency and synthesizability
patterns. However, at this stage failures originate externally and may diverge from
$\pi_1$'s own generation behavior, so the model learns to avoid errors it may
rarely produce while its actual blind spots remain unaddressed. This is formalized as Challenge~\circled{1}.

\subsection{Stage 2: On-Policy Hard Negative Mining}
\label{sec:stage2}

\begin{figure}
    \centering
% \end{figure}
    \includegraphics[width=0.985\linewidth]{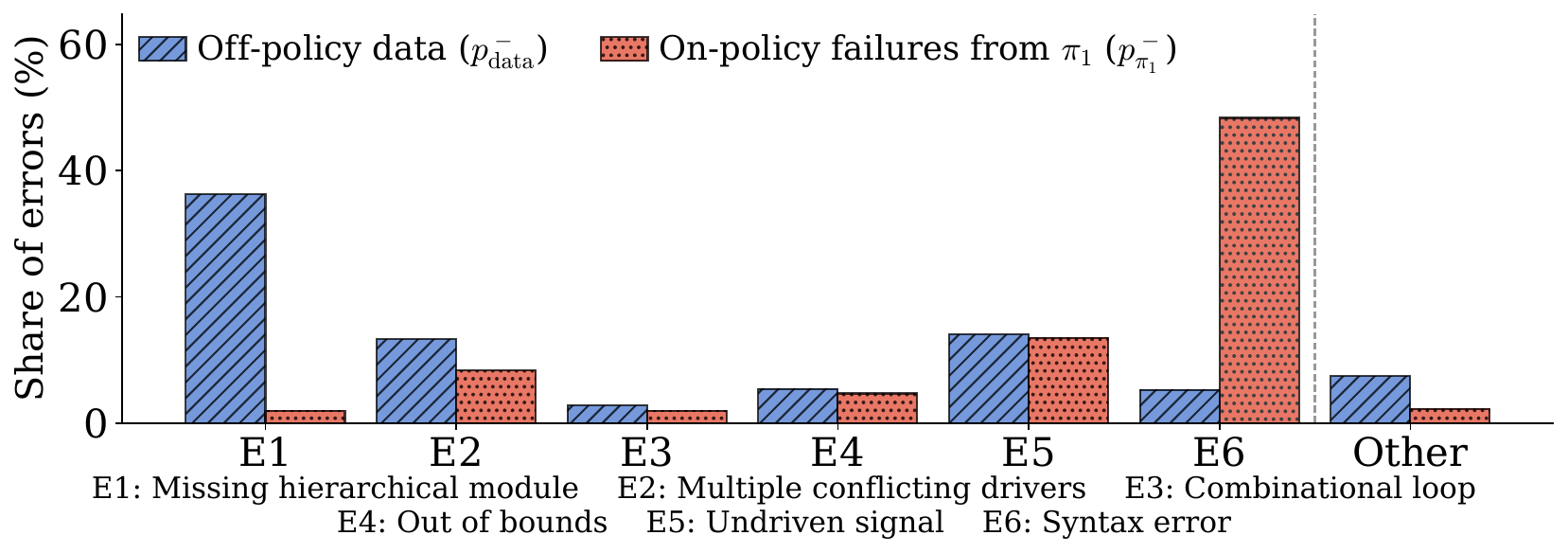}
    \smallerspacecaption
    \caption{Error distribution: off-policy data ($p_{\text{data}}^{-}$) vs.\ on-policy failures from $\pi_1$ ($p_{\pi_1}^{-}$) on the same prompts.}
    \label{fig:on_policy_vs_off_policy}

\vspace{5pt}
% \begin{figure}
    \includegraphics[width=0.9\linewidth]{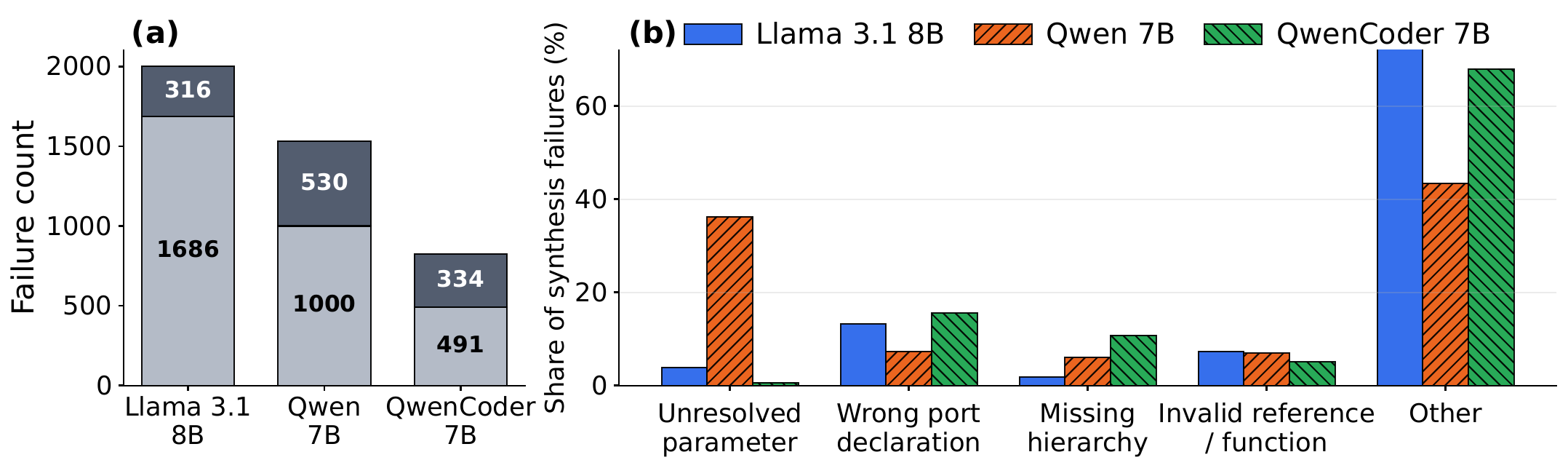}
     \smallerspacecaption
    \caption{Cross-model failure analysis after Stage~1. (a)~Failure counts by error type. (b)~Synthesis failure profiles per category.}
    \label{fig:cross_model_profiles}
\end{figure}

\indent\textbf{Challenge~\circled{1} Off-Policy Distribution Mismatch.} Preference optimization methods (\textit{e.g.}, KTO) assume that undesirable samples in training are representative of errors actually produces at generation time~\cite{tajwar2024preference}. However, the offline failure
distribution $p_{\text{data}}^{-}(y)$ may differ from the model's own
$p_{\pi_1}^{-}(y)$. Fig.~\ref{fig:on_policy_vs_off_policy} confirms
this on $\mathcal{D}_{\text{mine}}$. Having seen the offline dataset, $\pi_1$ avoids
its dominant error categories (\textit{e.g.}, missing hierarchical modules), while errors that $\pi_1$ frequently generates (\textit{e.g.}, syntax errors) are sparse in $\mathcal{D}_{\text{mine}}$. Off-policy negatives alone therefore cannot resolve model's actual blind spots.

\begin{figure}[t]
\centering
    \includegraphics[width=0.87\linewidth]{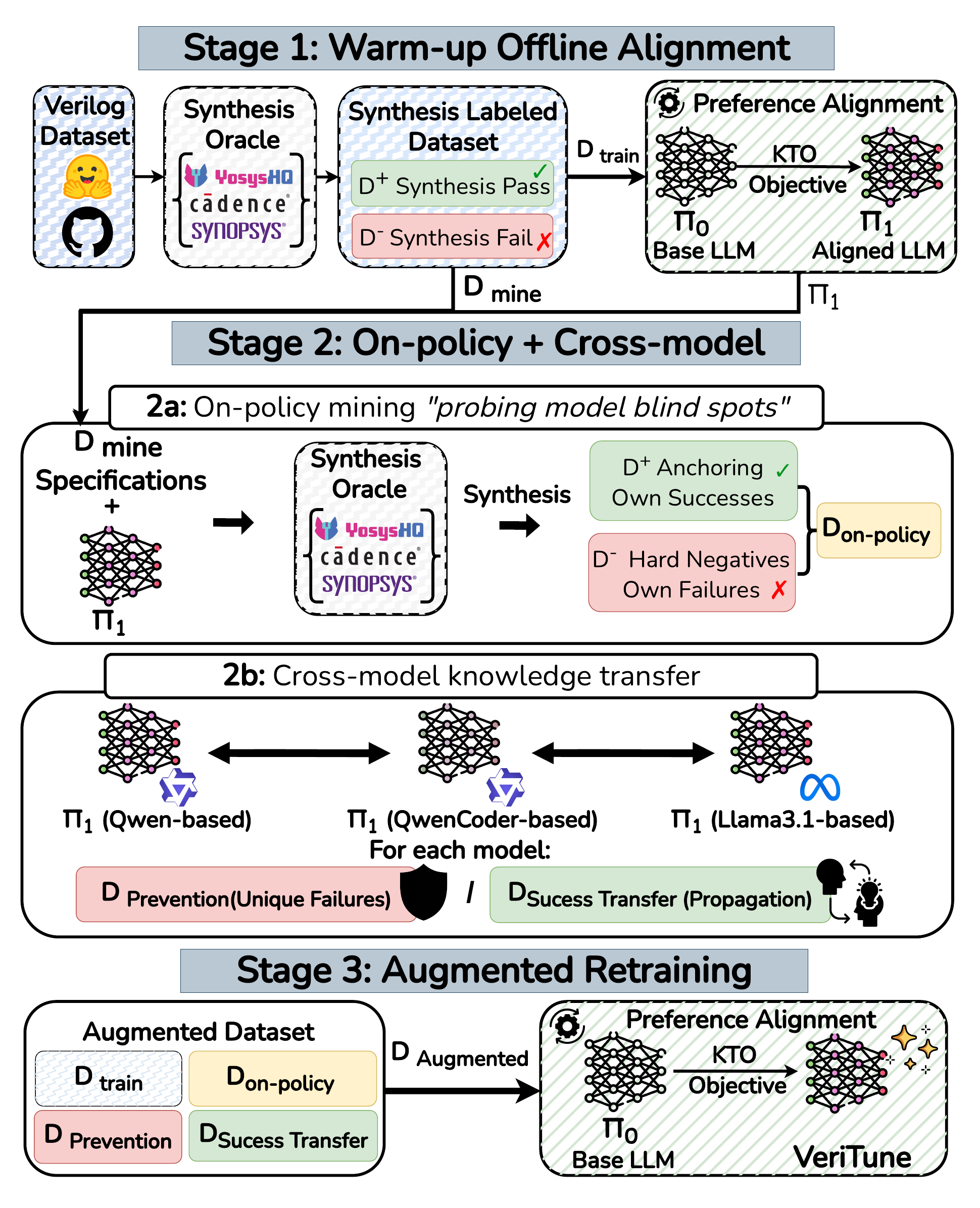}
    \smallerspacecaption
    \caption{Overview of \texttt{VeriTune} (3-stage training) pipeline.}
    \label{fig:VeriTune_framework}
    
\end{figure}

\textbf{Solution~\circled{1} On-policy Hard Negative Mining.} To address this challenge, \texttt{VeriTune}
adapts hard negative mining~\cite{shrivastava2016hardnegMining} from classification,
where models improve by training on negatives they find hardest to separate from
positives. We probe $\pi_1$ knowledge on $\mathcal{D}_{\text{mine}}$
(Fig.~\ref{fig:VeriTune_framework}, Stage~2a), by generating an RTL sample per prompt
and evaluating each through synthesis, yielding mined negatives
$\mathcal{D}_{\text{on}}^{-}$ and positives $\mathcal{D}_{\text{on}}^{+}$.

We define \textit{hard negatives} as policy-specific  synthesis failure outputs that the warmed-up model ($\pi_1$) generates with high likelihood
(\textit{i.e.}, at low temperature). %but that fail. 
Standard offline training
exposes the model to \textit{easy negatives}, where patterns are far from its own failure distribution. 
Mining the model's own failures and training on them instead applies \emph{a targeted negative gradient} refining the
decision boundary where it is error-prone.

\textbf{Challenge~\circled{2} Sequence-Level Penalization in Formal Languages.}
While on-policy hard negatives provide a precise learning signal, augmenting the
training set with all mined failures is undesirable for formal languages like
Verilog because KTO applies its negative gradient uniformly across the generated token sequence. 
Unlike natural language where a single token error rarely invalidates the
output, one misplaced token fails an entire Verilog design. 
A structurally sound module is penalized in full for a single syntactic error, including the majority of
tokens that are valid Verilog. Repeated exposure degrades the model's foundational Verilog vocabulary. Incorporating
all mined syntax failures raises the syntax error rate back to near-baseline levels
(Section~\ref{sec:main_results}) confirming this effect.

\textbf{Solution~\circled{2} Syntax-Synthesis Partitioning and Positive Anchoring.}
To address this challenge, \texttt{VeriTune} partitions mined failures $\mathcal{D}_{\text{on}}^{-}$ into synthesis failures
($\mathcal{D}_{\text{on, synth}}^{-}$) and syntax failures
($\mathcal{D}_{\text{on, syntax}}^{-}$). Synthesis failures represent fundamentally
flawed hardware patterns (\textit{e.g.}, multi-driven nets, missing modules) where
penalizing the full sequence is justified, thus are all augmented. For syntax
failures, only a balanced subset matching the synthesis failure count is retained,
providing negative feedback without eroding the model's Verilog vocabulary. To
further prevent this degradation, we introduce \textit{positive anchoring}, inspired
by experience replay~\cite{lin1992experiencereplay}. We sample from the model's own
synthesizable generations ($\mathcal{D}_{\text{on}}^{+}$), anchoring it to patterns
it already produces correctly. This counterbalances hard negatives, preserving
Verilog fluency while addressing structural blind spots.

\subsection{Cross-Model Knowledge Transfer}
\label{sec:cross_model}

\indent\textbf{Challenge~\circled{3} Limited Failure Coverage from a Single Model.}
On-policy mining is inherently bounded by the target model's hypothesis space.
Fig.~\ref{fig:cross_model_profiles} shows the failure profiles of three Stage~1
models ($\pi_1$), each aligned on the same $\mathcal{D}_{\text{train}}$. The profiles
remain distinct, with Qwen-7B dominated by unresolved parameters, Llama-3.1-8B by
wrong port declarations, and QwenCoder-7B by missing hierarchy. Identical alignment
data does not converge their failure modes, which instead reflect differences in
pre-training and architecture. Furthermore, when a model consistently fails a prompt,
self-mining teaches what to avoid but provides no correct implementation to learn
from.

\textbf{Solution~\circled{3} Cross-Model Knowledge Transfer.} To expand the learning
signal beyond a single model's experience, \texttt{VeriTune} leverages multiple
open-source LLMs with distinct architectures and pre-training
(Fig.~\ref{fig:VeriTune_framework}, Stage~2b), addressing both limitations as
follows.

\noindent\textbf{Preventive Negative Injection.} 
Auxiliary models supply failures
that the target has not made. While failures by a target is already captured by its own on-policy mining, the gap lines in prompts that the target passes but an
auxiliary model fails on. We inject those auxiliary failures into the training pool,
exposing the target to invalid structural patterns it could produce but has not,
so it learns to avoid them preemptively.

\noindent\textbf{Cross-Model Success Transfer.} Unlike natural language where cross-model transfer risks stylistic inconsistency, Verilog's formal syntax makes any synthesizable design a valid training signal. 
Therefore, where the target fails but an
auxiliary succeeds, the auxiliary's synthesizable output is added as desirable and the target's failure as undesirable. Both enter the KTO objective independently, enabling 
transfer without paired preferences. 

\subsection{Stage 3: Augmented Retraining}
\label{sec:stage3}

\indent\textbf{Challenge~\circled{4} Instability Under Iterative Optimization.}
The on-policy augmented data is constructed as
% \vspace{-10pt}
\begin{equation}
\mathcal{D}_{\text{on}} = \mathcal{D}_{\text{on, synth}}^{-} \cup \text{Sample}(\mathcal{D}_{\text{on, syntax}}^{-}) \cup \text{Sample}(\mathcal{D}_{\text{on}}^{+})
\end{equation}
An intuitive approach is to continue preference optimization from $\pi_1$ using
$\mathcal{D}_{\text{on}} \cup \mathcal{D}_{\text{cross}}$, where
$\mathcal{D}_{\text{cross}}$ denotes cross-model transfer data. However, these
negatives come from the model itself, concentrating penalties on its current
generation patterns. Without sufficient positives to counterbalance, the model learns
that the best way to avoid synthesis rejection is to not generate functional code at
all. This \textit{generation collapse} produces natural-language instructions and
comment-only skeletons (\textit{e.g.}, \texttt{//...}) instead of Verilog, as quantified
in Section~\ref{sec:stability}.

\textbf{Solution~\circled{4} Retraining from Base.} We construct the final
training set
$\mathcal{D}_{\text{aug}} = \mathcal{D}_{\text{train}} \cup \mathcal{D}_{\text{on}} \cup \mathcal{D}_{\text{cross}}$,
discard the intermediate weights, and retrain from  base model $\pi_0$
(Fig.~\ref{fig:VeriTune_framework}, Stage~3). This re-anchors the model to its
pre-trained knowledge ($\pi_\text{ref}$ in Section~\ref{sec:kto_objective}) and keeps
desirable samples an active learning signal, combining the original training data
with mined synthesis feedback while avoiding instability of iterative
fine-tuning.

%% file: texfiles/Sec4_Exp.tex
\section{Experimental Setup}
\label{sec:exp_setup}

Our  dataset is built from RTLCoder~\cite{liu2024rtlcoder} (26,532 samples),
of which 58.2\% pass synthesis.\footnote{Other datasets like PyraNet~\cite{nadimi2025pyranet} also shares the same problem such that only 50.2\% of its 692K samples are synthesizable.} 
Failures are dominated by missing hierarchical
modules (14.9\%) and undriven signals (5.8\%). We split it 40/30/30 into
$\mathcal{D}_{\text{train}}$, $\mathcal{D}_{\text{mine}}$, and
$\mathcal{D}_{\text{test}}$ (7,900 samples), and also evaluate \texttt{VeriTune} on
VerilogEval~\cite{liu2023verilogeval} and RTLLM~\cite{lu2024rtllm}.

\texttt{VeriTune} is applied to Qwen-2.5-7B, QwenCoder-2.5-7B, and Llama-3.1-8B
Instruct models, each using the other two as auxiliaries.
% , plus five 1B--32B models for scaling.
Baselines for comparison include
RTLCoder-7B~\cite{liu2024rtlcoder}, OriGen-7B~\cite{cui2024origen},
VeriThoughts-7B~\cite{yubeatonverithoughts}, RTL-PPA~\cite{zhao2025rtlppa}, and
VeriReason-7B~\cite{wang2025verireason}.
% ; VeriRL~\cite{teng2025verirl} is excluded as its models are unavailable. 
We report \textbf{Synth@1}, whether a generated output passes synthesis oracle,
across all benchmarks, and \textbf{Func@1}, functional pass rate, on VerilogEval over 20 trials~\cite{chen2021codex}.

\texttt{VeriTune} uses Yosys (with \textit{Nangate 45nm}) as synthesis engine. An
output is synthesizable if parsing, elaboration, and mapping is complete without errors.
Cross-checked against \textit{Cadence Genus} on 1,000 designs (500 Yosys-synthesizable, 500
non-synthesizable), Yosys agrees on 92.9\% of them with zero false positives. 
All 71
disagreements are designs Yosys rejects but \textit{Genus} accepts by inserting loop-breaking
buffers or discarding simulation-only system tasks. A design that synthesizes only
under such repairs is not faithful to the intended hardware, so Yosys is the more
conservative oracle.
Models are fine-tuned on A100 GPUs with LoRA~\cite{hu2022lora} $r{=}32$, $\beta{=}0.1$,
$\lambda_D{=}1.0$, $\lambda_U{=}1.3$, $lr=5{\times}10^{-5}$. Synth@1 varies under 7 points across $\beta\in\{0.05,0.2\}$,
$\lambda_U\in\{1.0,1.5\}$.

%% file: texfiles/Sec5_Results.tex
% \vspace{-3pt}
\section{Results}
\label{sec:results}

This section evaluates \texttt{VeriTune}'s synthesis performance
(Section~\ref{sec:main_results}), justifies design decisions
(Sections~\ref{sec:sft_vs_kto}--\ref{sec:stability}), and assesses functional correctness
(Section~\ref{sec:functional}).

% \vspace{-1mm}
\subsection{Synthesis Performance of \texttt{VeriTune}}
\label{sec:main_results}

\begin{table}[t]
\centering
\footnotesize
\setlength{\tabcolsep}{3.5pt}
\renewcommand{\arraystretch}{0.9}
\caption{Synthesis comparison of \texttt{VeriTune} with state-of-the-art on 
$\mathcal{D}_{\text{test}}$. 
{\color{darkgreen}$\uparrow$} higher is better; {\color{red}$\downarrow$} lower is better. $\Delta$ is the Synth@1 gain over each model's pretrained baseline.}
\smallerspacecaption
\label{tab:main_results}
\begin{tabular}{@{}llcccc@{}}
\toprule
& & \textbf{Synth@1} & & \multicolumn{2}{c}{\textbf{Failures} {\color{red}$\downarrow$} \textbf{(\%)}} \\
\cmidrule(lr){5-6}
\textbf{Model} & \textbf{Method} & {\color{darkgreen}$\uparrow$}\textbf{(\%)} & $\boldsymbol{\Delta}$ & \textbf{Syntax} & \textbf{Synth.} \\
\midrule
\multicolumn{6}{@{}l}{\textit{RTL-specialized models}} \\
\rowcolor{gray!15} VeriThoughts-7B~\cite{yubeatonverithoughts} & SFT & 56.0 & --- & 31.1 & 12.9 \\
\rowcolor{gray!15} PPA-RTL$^{\dagger}$~\cite{zhao2025rtlppa}   & DPO & 64.3 & --- & 21.3 & 14.0 \\
\rowcolor{gray!15} RTLCoder-7B~\cite{liu2024rtlcoder}          & SFT & 68.9 & --- & 14.3 & 16.8 \\
\rowcolor{gray!15} OriGen-7B~\cite{cui2024origen}              & SFT & 75.5 & --- & 16.0 &8.5 \\
\rowcolor{gray!15} VeriReason-7B~\cite{wang2025verireason}     & RL  & 81.4 & --- &7.6 & 11.0 \\
\midrule
\multicolumn{6}{@{}l}{\textit{Ours, applied to instruction-tuned models}} \\
\rowcolor{yellow!25} Llama-3.1-8B & Pretrained & 16.9 & --- & 42.8 & 40.3 \\
\rowcolor{green!20} \quad + \textbf{\texttt{VeriTune}} & KTO & \textbf{85.9}
  & \textbf{+69.0} & \textbf{11.4} & \textbf{\phantom{0}2.7} \\[1pt]
\rowcolor{yellow!25} Qwen-2.5-7B & Pretrained & 60.1 & --- & 14.8 & 25.1 \\
\rowcolor{green!20} \quad + \textbf{\texttt{VeriTune}} & KTO & \textbf{94.1}
  & \textbf{+34.0} & \textbf{\phantom{0}3.0} & \textbf{\phantom{0}2.9} \\[1pt]
\rowcolor{yellow!25} QwenCoder-2.5-7B & Pretrained & 77.5 & --- & 18.6 &3.9 \\
\rowcolor{green!20} \quad + \textbf{\texttt{VeriTune}} & KTO & \textbf{96.0}
  & \textbf{+18.5} & \textbf{\phantom{0}2.4} & \textbf{\phantom{0}1.6} \\
\bottomrule
\end{tabular}
\smallerspacecaption
{\scriptsize $^{\dagger}$Best across PPA-RTL's published model variants.}

% \vspace{8pt}
% \centering
% \footnotesize
% \setlength{\tabcolsep}{3pt}
% \renewcommand{\arraystretch}{0.9}
% \caption{\texttt{VeriTune} across model scales on $\mathcal{D}_{\text{test}}$
% (Synth@1 \%, {\color{darkgreen}$\uparrow$}), through positive anchoring.}
% \smallerspacecaption
% \label{tab:scaling}
% \begin{tabular}{@{}lccccc@{}}
% \toprule
% \textbf{Model} & \textbf{Pretrained} & \textbf{Stage 1} & \textbf{On-policy} & \textbf{+Anchor} & $\boldsymbol{\Delta}$ \\
% \midrule
% Llama-3.2-1B       &7.8 & 45.5 & 64.6 & \cellcolor{green!20}\textbf{73.6} & +65.8 \\
% QwenCoder-2.5-1.5B & 40.6 & 77.4 & 80.6 & \cellcolor{green!20}\textbf{81.5} & +40.9 \\
% Gemma-3-4B         & 52.2 & 71.4 & 79.8 & \cellcolor{green!20}\textbf{83.1} & +30.9 \\
% Qwen-2.5-14B       & 69.7 & 80.6 & 84.6 & \cellcolor{green!20}\textbf{85.9} & +16.2 \\
% Qwen3-32B          & 70.4 & 84.3 & ---  & \cellcolor{green!20}\textbf{89.2} & +18.8 \\
% \bottomrule
% \end{tabular}
\end{table}
\vspace{5pt}

\begin{table}[h]
\centering
\footnotesize
\setlength{\tabcolsep}{1pt}
\renewcommand{\arraystretch}{1.0}
\caption{Progressive \texttt{VeriTune} results across model scales on
$\mathcal{D}_{\text{test}}$. Each row adds one component to the previous stage.
{\color{darkgreen}$\uparrow$} higher is better; {\color{red}$\downarrow$} lower is better.}
% \smallerspacecaption
\label{tab:scaling}
\begin{tabular}{@{}l c cc@{}}
\toprule
\multirow{2}{*}{\textbf{Training variant}} & \multirow{2}{*}{\textbf{Synth@1 {\color{darkgreen}$\uparrow$} (\%)}} & \multicolumn{2}{c}{\textbf{Failures {\color{red}$\downarrow$} (\%)}} \\
\cmidrule(lr){3-4}
& & \textbf{Syntax} & \textbf{Synth.} \\
\midrule
\midrule
\multicolumn{4}{l}{\textit{Llama-3.2-1B}} \\
\midrule
\rowcolor{yellow!25} Pretrained                  & 7.8 & 70.7 & 21.4 \\
\rowcolor{green!3}  + Stage~1 (off-policy)       & 45.5 & 39.6 & 15.0 \\
\rowcolor{green!7}  + On-policy (all failures)   & 54.9 & 33.0 & 12.1 \\
\rowcolor{green!9}  + On-policy (synthesis failures only) & 57.9 & 33.6 & 8.4 \\
\rowcolor{green!15}  + On-policy (balanced)       & 64.6 & 27.5 & 7.9 \\
\rowcolor{green!25} + Positive anchoring         & \textbf{73.6} & \textbf{20.2} & \textbf{6.2} \\
\midrule
\multicolumn{4}{l}{\textit{QwenCoder-2.5-1.5B}} \\
\midrule
\rowcolor{yellow!25} Pretrained                  & 40.6 & 32.7 & 26.7 \\
\rowcolor{green!3}  + Stage~1 (off-policy)       & 77.4 & 12.2 & 6.4 \\
\rowcolor{green!11}  + On-policy (all failures)   & 79.6 & 14.8 & 5.6 \\
\rowcolor{green!10}  + On-policy (synthesis failures only) & 79.4 & 16.4 & 4.2 \\
\rowcolor{green!16}  + On-policy (balanced)       & 80.6 & 15.1 & 4.4 \\
\rowcolor{green!25} + Positive anchoring         & \textbf{81.5} & \textbf{12.4} & \textbf{6.1} \\
\midrule
\multicolumn{4}{l}{\textit{Gemma-3-4B}} \\
\midrule
\rowcolor{yellow!25} Pretrained                  & 52.2 & 32.8 & 15.0 \\
\rowcolor{green!3}  + Stage~1 (off-policy)       & 71.4 & 21.7 & 6.9 \\
\rowcolor{green!9}  + On-policy (all failures)   & 75.8 & 17.5 & 6.7 \\
\rowcolor{green!4}  + On-policy (synthesis failures only) & 72.2 & 23.7 & 6.1 \\
\rowcolor{green!16}  + On-policy (balanced)       & 79.8 & 13.7 & 6.5 \\
\rowcolor{green!25} + Positive anchoring         & \textbf{83.1} & \textbf{10.8} & \textbf{6.1} \\
\midrule
\multicolumn{4}{l}{\textit{Qwen-2.5-14B}} \\
\midrule
\rowcolor{yellow!25} Pretrained                  & 69.7 & 13.1 & 17.2 \\
\rowcolor{green!5}  + Stage~1 (off-policy)       & 80.6 & 15.5 & 3.9 \\
\rowcolor{green!14}  + On-policy (all failures)   & 83.6 & 14.2 & 2.2 \\
\rowcolor{green!3}  + On-policy (synthesis failures only) & 79.4 & 18.4 & 2.2 \\
\rowcolor{green!18}  + On-policy (balanced)       & 84.6 & 12.8 & 2.5 \\
\rowcolor{green!25} + Positive anchoring         & \textbf{85.9} & \textbf{11.7} & \textbf{2.4} \\
\midrule
\multicolumn{4}{l}{\textit{Qwen3-32B}} \\
\midrule
\rowcolor{yellow!25} Pretrained                  & 70.4 & 13.1 & 16.5 \\
\rowcolor{green!5}  + Stage~1 (off-policy)       & 84.3 & 12.7 & 2.9 \\
\rowcolor{green!5}  + On-policy (all failures)   & -- & -- & -- \\
\rowcolor{green!5}  + On-policy (synthesis failures only) & -- & -- & -- \\
\rowcolor{green!5}  + On-policy (balanced)       & -- & -- & -- \\
\rowcolor{green!25} + Positive anchoring         & \textbf{89.2} & \textbf{8.8} & \textbf{2.0} \\
\bottomrule
\end{tabular}
\end{table}

\begin{table}[t]
\centering
\footnotesize
\setlength{\tabcolsep}{5pt}
\renewcommand{\arraystretch}{0.8}
\caption{SFT vs.\ KTO on Qwen-2.5-7B. {\color{darkgreen}$+$}:
synthesizable, {\color{red}$-$}: non-synthesizable.}
\smallerspacecaption
\label{tab:sft_vs_kto}
\begin{tabular}{@{}llccc@{}}
\toprule
& & \textbf{Synth@1} & \multicolumn{2}{c}{\textbf{Failures} {\color{red}$\downarrow$} \textbf{(\%)}} \\
\cmidrule(l){4-5}
\textbf{Method} & \textbf{Data} & {\color{darkgreen}$\uparrow$}\textbf{(\%)} & \textbf{Syntax} & \textbf{Synth.} \\
\midrule
\rowcolor{yellow!25} Pretrained & --- & 60.1 & 14.8 & 25.0 \\
\midrule
SFT & 5K$^{\color{darkgreen}+}$ & 53.0 & 12.3 & 34.6 \\
SFT & 10K$^{\color{darkgreen}+}$ & 74.2 & 12.1 & 13.1 \\
SFT+UL & 5K$^{\color{darkgreen}+}$+5K$^{\color{red}-}$ & 70.5 & 22.3 &7.1 \\
GRPO~\cite{shao2024deepseekmath} & 5K$^{\color{darkgreen}+}$+5K$^{\color{red}-}$ & 75.3 & 10.1 & 14.5 \\
\rowcolor{green!20} \textbf{KTO (Stage~1)} & 5K$^{\color{darkgreen}+}$+5K$^{\color{red}-}$ & \textbf{80.7} & 12.7 &6.5 \\
\bottomrule
\end{tabular}
\end{table}

\begin{table*}[t]
\centering
\small
\setlength{\tabcolsep}{1.5pt}
\renewcommand{\arraystretch}{0.8}
\caption{Progressive pipeline results for \texttt{VeriTune}. Each row adds one component to the 
previous stage. Parentheses denote percentage-point improvement over pretrained. Optimization direction: 
{\color{darkgreen}$\uparrow$} higher is better; {\color{red}$\downarrow$} lower is better.}
\smallerspacecaption
\label{tab:progressive}
\begin{tabular}{@{}l*{3}{c cc}@{}}
\toprule
& \multicolumn{3}{c}{\textbf{QwenCoder-2.5-7B}}
& \multicolumn{3}{c}{\textbf{Qwen-2.5-7B}}
& \multicolumn{3}{c}{\textbf{Llama-3.1-8B}} \\
\cmidrule(lr){2-4} \cmidrule(lr){5-7} \cmidrule(lr){8-10}
& & \multicolumn{2}{c}{\textbf{Failures {\color{red}$\downarrow$} (\%)}}
& & \multicolumn{2}{c}{\textbf{Failures {\color{red}$\downarrow$} (\%)}}
& & \multicolumn{2}{c}{\textbf{Failures {\color{red}$\downarrow$} (\%)}} \\
\cmidrule(lr){3-4} \cmidrule(lr){6-7} \cmidrule(lr){9-10}
\textbf{Training variant}
& \textbf{Synth@1 {\color{darkgreen}$\uparrow$} (\%)} & \textbf{Syntax} & \textbf{Synth.}
& \textbf{Synth@1 {\color{darkgreen}$\uparrow$} (\%)} & \textbf{Syntax} & \textbf{Synth.}
& \textbf{Synth@1 {\color{darkgreen}$\uparrow$} (\%)} & \textbf{Syntax} & \textbf{Synth.} \\
\midrule
\rowcolor{gray!15} Pretrained
  & 77.5 & 18.6 & 3.9
  & 60.1 & 14.8 & 25.0
  & 16.9 & 42.8 & 40.4 \\
KTO (off-policy)
  & 89.0 & 6.5 & 4.4
  & 80.8 & 12.3 & 6.9
  & 72.5 & 11.4 & 16.1 \\
\midrule
+ On-policy (all failures)
  & 90.5 & 6.2 & 3.3
  & 82.4 & 14.9 & 2.7
  & 73.5 & 15.7 & 10.6 \\
+ On-policy (synthesis only failures)
  & 86.9 & 10.6 & 2.6
  & 80.2 & 17.2 & 2.7
  & 74.1 & 22.4 & 3.5 \\
+ On-policy (balanced syntax/synthesis)
  & 93.3 & 2.9 & 3.8
  & 87.2 & 9.5 & 3.3
  & 74.8 & 17.2 & 8.0 \\
+ Positive anchoring
  & 94.2 & 2.3 & 3.4
  & 88.1 & 8.8 & 3.1
  & 75.1 & 15.7 & 11.1 \\
\midrule
+ Cross-model (Preventive injection)
  & 94.9 & 2.0 & 3.1
  & 90.4 & 6.8 & 2.8
  & 78.7 & 11.3 & 10.0 \\
\rowcolor{green!35} \textbf{+ Cross-model (Success transfer)}
  & \textbf{96.0} & \textbf{2.5} & \textbf{1.6}
  & \textbf{94.1} & \textbf{3.0} & \textbf{3.0}
  & \textbf{85.9} & \textbf{11.4} & \textbf{2.7} \\
\bottomrule
\end{tabular}
\end{table*}

Table~\ref{tab:main_results} compares \texttt{VeriTune} against RTL-specialized
models on the 7,900-sample test set. QwenCoder-2.5-7B reaches 96.0\% Synth@1,
outperforming all SFT-based methods and RL-based approach. Notably, \texttt{VeriTune} outperforms VeriThoughts (56.0\%), which trains only on
synthesizable Verilog, indicating that penalizing non-synthesizable samples beats
filtering them out.

PPA-RTL illustrates the same gap from the opposite direction. Post-synthesis metrics
exist only for designs that already synthesize, so a design that fails synthesis
produces no PPA metrics. RTL-PPA's best variant reaches only 64.3\% Synth@1, making
synthesizability a prerequisite to PPA optimization rather than a byproduct.
Note that our pipeline is applied to
instruction-tuned models rather than RTL-specialized ones, isolating the effect of
preference alignment.

\begin{figure}[t]
    \centering
\includegraphics[width=0.975\linewidth]{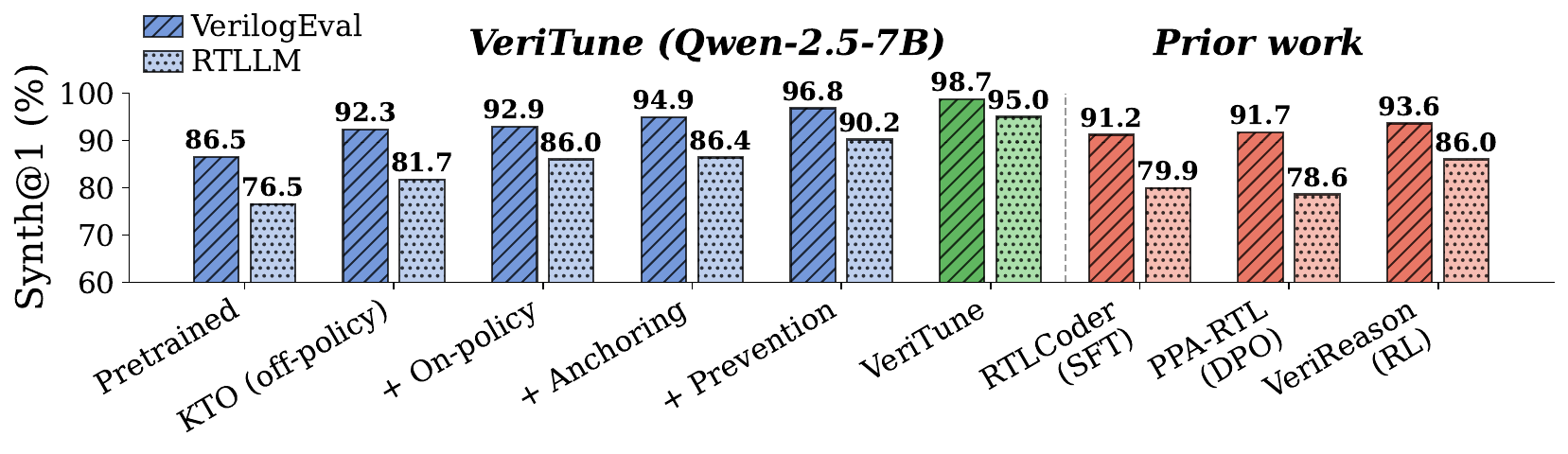}
    \smallerspacecaption
    \caption{Comparison of Synth@1 for \texttt{VeriTune} (Qwen-2.5-7B) on
VerilogEval~\cite{liu2023verilogeval} and RTLLM~\cite{lu2024rtllm} against prior work.}
    \label{fig:progressive_benchmarks}
\end{figure}

Table~\ref{tab:progressive} reports progressive results, each row adding one
component to the previous configuration. Off-policy KTO (Stage~1) delivers the
largest single gain  (up to +55.6
points for Llama) by bringing synthesis awareness into the base models. On-policy mining with balanced negatives yields the second largest gain
(up to +6.4), confirming that a model's own failures supervise effectively
(Solution~\circled{1}), and positive anchoring adds consistent gains on top
(Solution~\circled{2}). Cross-model prevention contributes up to +3.6
(Solution~\circled{3}), while success transfer produces the best results of 96.0\%,
94.1\%, and 85.9\%. These gains
transfer externally to standard benchmarks (Fig.~\ref{fig:progressive_benchmarks}), raising VerilogEval~\cite{liu2023verilogeval} 
from 86.5\% to 98.7\% and RTLLM~\cite{lu2024rtllm} from 76.5\% to 95.0\%, outperforming all prior works. The gains also hold across model scale, as \texttt{VeriTune} improves synthesizability on models from 1B to 32B parameters
(Table~\ref{tab:scaling}), with the largest gains achieved on the weakest starting points and
identical data splits throughout.

\subsection{Why Preference Alignment?}
\label{sec:sft_vs_kto}

A key question is whether SFT on synthesizable RTL alone can match preference alignment. Table~\ref{tab:sft_vs_kto} compares four alternatives on Qwen-2.5-7B under
identical hyperparameters.
As shown, SFT on 5K synthesizable samples cuts
syntax errors (14.8\% to 12.3\%) but raises synthesis failures (25.0\% to 34.6\%),
falling below the pretrained baseline. 
This confirms that positive examples alone are insufficient.
Without negatives, the model produces fluent
yet structurally flawed Verilog. Doubling to 10K reaches 74.2\% Synth@1, still short
of KTO's 80.7\% with half the positives, confirming that learning what to avoid matters as much as
learning what to generate.
%The gain comes from the objective, not the negatives alone. 
Unlikelihood training on
the \emph{same} data reaches 70.5\% Synth@1, confirming that negatives help, but
trails KTO by ten points with far higher syntax failures (22.3\% vs.\ 12.7\%). Finally, GRPO,
using the same oracle as a verifiable reward ($K{=}4$ per step), reaches 75.3\% while
requiring generation and synthesis at every step, whereas \texttt{VeriTune} exceeds
it entirely offline.

\subsection{Why On-Policy vs.\ Off-Policy Negatives?}
\label{sec:onpolicy_vs_offpolicy}
After establishing the importance of negative supervision, we next examine 
whether the \textit{source} of negatives matters. We compare on-policy negatives 
mined from the model's own failures against off-policy negatives sampled from 
pre-existing data.
Both strategies draw from mining split $\mathcal{D}_{\text{mine}}$, isolating the effect of data source. For off-policy, both random sampling (uncurated mix of positives and negatives) and curated distributions matching on-policy failure ratios are evaluated.

The results in Table~\ref{tab:onpolicy_offpolicy} reveal three findings. \textbf{First}, \textit{random off-policy
augmentation provides negligible benefit}, yielding only 0.3 to 0.8 points over the
Stage~1 baseline (80.8\%). \textbf{Second}, \textit{curated off-policy negatives may
even degrade performance}, dropping to 77.5\% when off-policy samples are selected to mirror $\pi_1$'s failure
distribution. The model then learns to avoid patterns it would never produce, while
its actual blind spots remain unaddressed (Challenge~\circled{1}).
\textbf{Third}, \textit{on-policy hard negatives provide strong supervision},
yielding 87.2\% against 78.6\% for curated off-policy at the same data volume. With
balancing and anchoring (Solution~\circled{2}), on-policy reaches 88.1\% with 3.1\%
synthesis failures.

\begin{table}[t!]
\centering
\scriptsize
\setlength{\tabcolsep}{1.6pt}
\renewcommand{\arraystretch}{1.0}
\caption{On- vs.\ off-policy augmentation on Qwen-2.5-7B.}
%higher{\color{darkgreen}$\uparrow$}/lower{\color{red}$\downarrow$} is better.}
\smallerspacecaption
\label{tab:onpolicy_offpolicy}
\begin{tabular}{@{}lccccccccccc@{}}
\toprule
& \textbf{Base} & \multicolumn{3}{c}{\textbf{Mixed}}
& \multicolumn{2}{c}{\textbf{Synth. only}} & \multicolumn{2}{c}{\textbf{All fail.}}
& \multicolumn{2}{c}{\textbf{Balanced}} & \textbf{+Anch.} \\
\cmidrule(lr){3-5}\cmidrule(lr){6-7}\cmidrule(lr){8-9}\cmidrule(lr){10-11}
& $\pi_1$ & Off & Off & Off & Off & On & Off & On & Off & On & On \\
\textit{Aug. size} & \textit{---} & \textit{530} & \textit{1{,}030} & \textit{1{,}530}
& \textit{530} & \textit{530} & \textit{1{,}530} & \textit{1{,}530}
& \textit{1{,}030} & \textit{1{,}030} & \textit{1{,}530} \\
\midrule
Synth@1 {\color{darkgreen}$\uparrow$}
 & \cellcolor{yellow!25}80.8 & 80.5 & 81.1 & 81.6 & 79.9 & 80.2 & 77.5 & 82.4
 & 78.6 & 87.2 & \cellcolor{green!20}\textbf{88.1} \\
Syntax {\color{red}$\downarrow$}
 & \cellcolor{yellow!25}12.2 & 12.0 & 11.4 & 11.2 & 13.2 & 17.2 & 16.0 & 14.9
 & 14.8 & \phantom{0}9.5 & \cellcolor{green!20}\phantom{0}\textbf{8.8} \\
Synth.\ fail {\color{red}$\downarrow$}
 & \cellcolor{yellow!25}\phantom{0}6.8 & \phantom{0}7.5 & \phantom{0}7.5 & \phantom{0}7.2
 & \phantom{0}6.8 & \phantom{0}2.7 & \phantom{0}6.5 & \phantom{0}2.6
 & \phantom{0}6.6 & \phantom{0}3.3 & \cellcolor{green!20}\phantom{0}\textbf{3.1} \\
\bottomrule
\end{tabular}

\vspace{5pt}
\centering
\small
\setlength{\tabcolsep}{4pt}
\renewcommand{\arraystretch}{0.75}
\caption{Func@1 (\%) on VerilogEval.} %{\color{darkgreen}$\uparrow$} higher is better.}
\smallerspacecaption
% \smallerspacecaption
\label{tab:functional}
\begin{tabular}{@{}lc@{}}
\toprule
\textbf{Model / Configuration} & \textbf{Func@1{\color{darkgreen}$\uparrow$} (\%)} \\
\midrule
\rowcolor{gray!15} RTLCoder-7B & 36.7 \\
\rowcolor{gray!15} VeriThoughts-14B & 43.7 \\
\rowcolor{gray!15} VeriReason-7B & 47.9 \\
\midrule
\rowcolor{yellow!25} Qwen-2.5-7B (Pretrained) & 25.6 \\
\midrule
Stage~1 ($\pi_1$) & \cellcolor{green!8}37.8\\
+ On-policy (balanced + anchors) & \cellcolor{green!35}\textbf{46.2} \\
+ Cross-model (prevention) & \cellcolor{green!13}41.7 \\
+ Cross-model (success transfer) & \cellcolor{green!20}43.6 \\
\bottomrule
\end{tabular}

\end{table}

\subsection{Training Stability}
\label{sec:stability}

\begin{figure}
    \centering
    \includegraphics[width=0.95\linewidth]{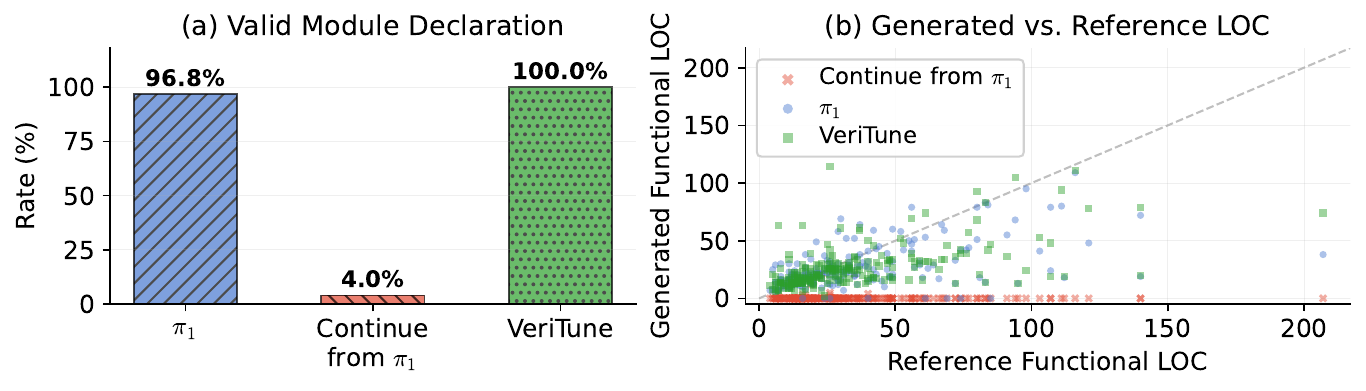}
    \smallerspacecaption
    \caption{Generation collapse under continued fine-tuning from $\pi_1$. (a)~Valid
module declarations drop to 4.0\%. (b)~Functional lines of code (LOC) falls to zero at all
complexities.}
    \label{fig:collapse}
    \end{figure}

After mining on-policy negatives ($\mathcal{D}_{\text{on}}$), a natural question is
whether to continue training from $\pi_1$ or retrain from the base model $\pi_0$.
Continuing from $\pi_1$ risks generation collapse (Challenge~\circled{4}). On 250
random $\mathcal{D}_{\text{test}}$ samples with Qwen-2.5-7B, only 4.0\% of outputs
from continued training contain a valid module declaration, against 96.8\% for
$\pi_1$ and 100.0\% for \texttt{VeriTune} (Fig.~\ref{fig:collapse}a), and median
functional tokens drop from 29 to 0. 
Fig.~\ref{fig:collapse}b shows collapse across all complexity levels: functional LOC remains near zero regardless of reference length. 
In contrast, retraining from $\pi_0$ restores integrity, with median functional tokens back to 28
and all 250 outputs valid.

\subsection{Functional Correctness}
\label{sec:functional}

\texttt{VeriTune} trains using synthesis-engine feedback.
% takes its training signal from the synthesis engine. 
We evaluate functional pass rate (Func@1) on
VerilogEval~\cite{liu2023verilogeval} to test whether optimizing
synthesizability sacrifices functional correctness or admits degenerate RTL (satisfying the oracle without implementing the specification).
As Table~\ref{tab:functional} shows, Func@1 remains above its pretrained baseline (25.6\%) consistently, peaking at 46.2\% after on-policy alignment and at 43.6\% after cross-model transfer. 
\texttt{VeriTune} outperforms RTLCoder-7B (36.7\%) and the larger VeriThoughts-14B (43.7\%) despite receiving no functional supervision. 
VeriReason achieves slightly higher functional accuracy, but \texttt{VeriTune} offers higher synthesizability (94.1\% vs.\ 81.4\% Synth@1, Table~\ref{tab:main_results}).
Fig.~\ref{fig:collapse}b likewise rules out degeneracy, as generated functional LOC tracks reference LOC at all complexity levels. 
This confirms that synthesis alignment and functional accuracy are
complementary, not competing objectives.

%% file: texfiles/Sec7_Conclusion.tex
% \vspace{-3mm}
\section{Conclusion}
\label{sec:Conclusion}

This paper introduced \texttt{VeriTune}, the first framework that treats 
synthesizability as an explicit training objective for LLM-based RTL code generation. 
\texttt{VeriTune} adopts on-policy mining to 
probe each model's synthesis knowledge to disclose its blind spots, 
enabling it to learn from its own failures rather than
static offline data alone. Cross-model knowledge transfer further broadens supervision beyond any 
single model's experience.
Experiments 
confirm consistent gains in synthesizability,
reaching up to 98.7\% Synth@1 on standard benchmarks and improving by up to 18.5
points over the pretrained baseline, with functional correctness improved by
1.7$\times$.
These results show that synthesis tools provide a verifiable learning signal for LLM
fine-tuning without human annotation, establishing synthesizability as a viable
training objective for RTL generation in real chip design flows.
Future work includes incorporating functional correctness as an explicit 
training signal alongside synthesizability, enhancing both
objectives.